\documentclass[10pt]{article}
\usepackage[letterpaper,hmargin=0.81in,top=0.81in,bottom=0.84in]{geometry}
\usepackage{amsmath,amssymb,booktabs,graphicx,tabularx,float}
\usepackage[hidelinks]{hyperref}
\hypersetup{pdfsubject={Streaming multimodal understanding},pdfauthor={Ru Yao, Zehua Zhang, Ruoxuan Yu, Biye Li, Bo Zheng},pdftitle={Tidal: Long-Horizon Memory for Streaming Multimodal Understanding}}
\usepackage{xcolor,times}
\definecolor{ink}{HTML}{1B222A}
\definecolor{slate}{HTML}{46647A}
\definecolor{slow}{HTML}{38663F}
\definecolor{accent}{HTML}{9D5227}
\definecolor{tint}{HTML}{EAF3E7}
\newif\ifTidalHTML
\makeatletter
\ifdefined\lx@InvisibleTimes\TidalHTMLtrue\fi
\makeatother
\ifdefined\iflatexml\TidalHTMLtrue\fi
\ifTidalHTML
\newcommand{\rowwash}{}
\else
\newcommand{\rowwash}{\rlap{\smash{\color{tint}\rule[-3.9pt]{\textwidth}{13.4pt}}}}
\fi
\newcommand{\panelref}[1]{\textcolor{accent}{\textbf{#1}}}

\renewcommand{\arraystretch}{1.14}
\newcommand{\paragraphhead}[1]{\par\smallskip\noindent\textbf{#1.}\enspace}
\newcolumntype{L}[1]{>{\raggedright\arraybackslash}p{#1}}
\makeatletter
\renewcommand{\section}{\@startsection{section}{1}{0pt}{-13pt}{6pt}{\normalfont\large\bfseries\color{ink}}}
\renewcommand{\subsection}{\@startsection{subsection}{2}{0pt}{-9pt}{4pt}{\normalfont\normalsize\bfseries\color{slate}}}
\long\def\@makecaption#1#2{\vskip5pt\small\noindent\textcolor{slate}{\textbf{#1.}}\enspace #2\par\vskip3pt}
\makeatother
\begin{document}
\twocolumn[{\centering\vspace*{-22pt}
{\LARGE\bfseries Tidal: Long-Horizon Memory for Streaming\\[3pt] Multimodal Understanding\par}
\vspace{10pt}
{\large Ru Yao$^{*}$\qquad Zehua Zhang$^{*}$\qquad Ruoxuan Yu$^{*}$\qquad Biye Li$^{\dagger}$\qquad Bo Zheng$^{\dagger}$\par}
\vspace{3pt}
{\large Taobao \& Tmall Group of Alibaba\par}
\ifTidalHTML
{\small $^{*}$Equal contribution.\quad $^{\dagger}$Corresponding authors.\par}
\fi
\vspace{10pt}
\begin{minipage}{\textwidth}\csname @namedef\endcsname{@captype}{figure}
\centering
\includegraphics[width=0.925\linewidth]{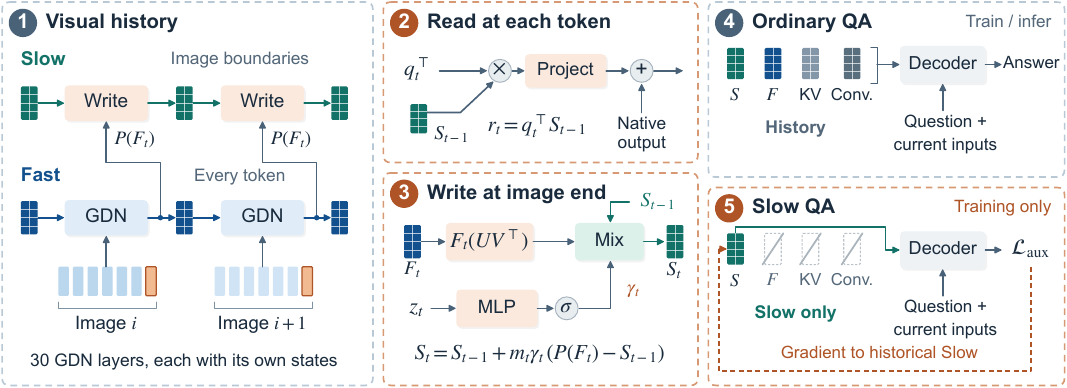}
\caption{\textbf{Tidal writes before the question arrives.} \panelref{1} Each outlined token ends an image. \panelref{2--3} At that token the layer reads the incoming Slow state, then mixes the updated Fast projection into Slow. \panelref{4--5} Both passes see the same question and choices. Crossed boxes mark the historical inputs withheld from Slow QA. Its loss reaches earlier writes through the dashed path. Inference uses the answer path in \panelref{4}.}
\label{fig:method}
\end{minipage}\par\vspace{6pt}}]

\ifTidalHTML\else
\begingroup
\renewcommand{\thefootnote}{\fnsymbol{footnote}}
\footnotetext[1]{Equal contribution.}
\footnotetext[2]{Corresponding authors.}
\endgroup
\fi
\section*{\centering Abstract}\noindent\emph{
Streaming multimodal models must retain visual evidence before they know what questions will be asked. Yet a model can answer correctly from recent visual tokens without learning to preserve that evidence. We introduce \textbf{Tidal}, a dual-timescale recurrent memory architecture for streaming multimodal understanding. Fast memory updates at every token. At visual boundaries, a learned gate controls how much information passes from fast to slow memory. We train the model with \textbf{Slow QA}, which asks the same question again with slow memory as the sole source of historical context. The answer loss can then supervise earlier writes without adding an inference pass. On the ItemMEM development set, adding Slow QA raises accuracy from 83.8\% to 93.0\%. On 94 questions that require recognizing the first object after its image leaves the attention window, accuracy rises from 57.4\% to 85.1\%. Blocking slow memory at inference reduces it to 56.4\%, indicating that the model uses the retained history when answering.}
\section{Introduction}
Two bags look nearly identical from the front. A side view reveals a distinctive buckle on the first one. Many images later, the model sees both bags from new angles and must identify the one it saw first. By then, the view that showed the buckle may have left the attention window.
\par
The timing of the question creates a problem for training. While the original view remains visible, the decoder can answer by attending to it directly. A correct answer gives little indication of what the model will remember once that view disappears.
\par
\paragraphhead{Learning from a later question}
Tidal encodes the history once. During training, the decoder answers the same question through two paths (Figure~\ref{fig:method}). The ordinary path uses all available context. The second keeps the question and choices intact but takes only Slow from the past. Even when ordinary QA succeeds, an error on this second path can teach the model to change what it writes at earlier image boundaries.
\paragraphhead{What improves at fixed capacity?}
Updating two states at every token achieves 89.4\% on ItemMEM. Overwriting the second state at image boundaries achieves 84.0\%. These historical controls motivate a closer test. Holding the gated architecture and inference procedure fixed, we find that adding Slow QA improves accuracy by 9.2 percentage points (pp) overall and 27.7 pp on distant identity questions.
\paragraphhead{Does the stored history matter?}
We restore the same history before each question. On distant questions, the model answers 80 of 94 correctly. Blocking Slow leaves 53 correct. Substituting Slow from another stream leaves only 37 correct on average, even though memory capacity stays the same.
\par
All identity questions target the first item. These single-seed results test recall of that item on a controlled development set. Recall at arbitrary positions remains open.
\clearpage
\section{Method}
\paragraphhead{Setting}
We encode a sequence of images before the question and choices arrive. The model writes without knowing the target.
\paragraphhead{Backbone}
We augment all 30 Gated Delta Network (GDN)~\cite{yang2024gated} layers of Qwen3.6-35B-A3B. Each layer maintains its own Fast and Slow states. The ten global-attention layers maintain a separate key-value (KV) history. We reset caches and recurrent states between examples.

\subsection{Two update schedules}
Follow panel 1 of Figure~\ref{fig:method} across two images. Fast processes every token and persists across images. Slow can change only at an image end, when Fast has integrated the current view with earlier ones.
Let \(F_t,S_t\in\mathbb{R}^{d_k\times d_v}\) denote the fast and slow states of one layer and head after processing token \(t\). Let \(x_t\) be the token representation, \(m_t\in\{0,1\}\) indicate write eligibility, and \(\gamma_t\) denote write strength. For a rank-\(r\) projection ($r=64$) with factors \(U\in\mathbb{R}^{d_v\times r}\) and \(V^\top\in\mathbb{R}^{r\times d_v}\), we define
\begin{align}
F_t &= \operatorname{GDN}(F_{t-1},x_t), \\
P(F_t) &= F_t(UV^\top), \\
S_t &= S_{t-1}+m_t\gamma_t\bigl(P(F_t)-S_{t-1}\bigr).
\label{eq:update}
\end{align}
Each head stores a full Slow matrix even for small $r$. When $m_t=0$, the write is an identity operation.

\paragraphhead{Readout ordering}
The query $q_t$ reads Slow before the write in Eq.~\eqref{eq:update}.
\begin{equation}
r_t=q_t^\top\, S_{t-1}.
\label{eq:slowread}
\end{equation}
The layer adds a learned projection of $r_t$ to its native output. At the end of image $i$, the incoming Slow state contains writes through image $i-1$. The write includes image $i$ and becomes available to the next token (Figure~\ref{fig:method}, panels 2--3).

\paragraphhead{Write strength}
At each historical image end ($m_t=1$), a gate controls how much to mix into Slow.
\[
\gamma_t=\sigma\bigl(f_\theta(z_t)\bigr).
\]
The gate takes a normalized hidden vector and summary statistics of the proposal and the incoming state. For each head we compute the mean and root mean square (RMS) of each matrix and the RMS of their difference. We apply RMS scaling to the state features. A two-layer network with a SiLU activation predicts a scalar shared across heads in each layer. The initial write strength is 0.5.

\paragraphhead{Retention across images}
A write at $u$ has a direct carry factor of $\prod\nolimits_{t=u+1}^{v}(1-m_t\gamma_t)$ at $v$. Only image ends attenuate this term. Later projections may also carry older evidence through Fast, so the product alone cannot predict recall.

\newpage\subsection{Slow QA during training}
\noindent The model encodes the stream before it sees the question. Let $C$ contain the resulting caches, $Q$ the question and visual choices, and $y$ the answer tokens.
\begin{center}\small
\begin{tabular*}{\linewidth}{@{\extracolsep{\fill}}ll@{}}
\toprule
\textbf{One history, two answer passes} & \textbf{When used}\\
\midrule
$C\gets\mathrm{Encode}(\mathrm{history})$ & Train and test\\
$\hat y\gets\mathrm{Decode}(Q,C)$ & Train and test\\
$C'\gets\mathrm{EmptyCache}()$ & Training only\\
$C'.\mathrm{Slow}\gets C.\mathrm{Slow}$ & Training only\\
$\hat y_s\gets\mathrm{Decode}(Q,C')$ & Training only\\
\bottomrule
\end{tabular*}
\end{center}
The ordinary pass reads Fast, Slow, visible KV entries and convolutional caches. The second starts with fresh Fast states and no prior tokens, KV entries or convolutional history. We reset position offsets and keep Slow read-only. The same decoder predicts $y$ in both passes. We optimize
\begin{equation}
\mathcal{L}=\mathcal{L}_{\mathrm{native}}+\lambda\mathcal{L}_{\mathrm{aux}},\qquad \lambda\in\{0.1,0.9\}.
\label{eq:slowonly}
\end{equation}
We omit the second pass for the control ($\lambda=0$). The auxiliary term averages cross-entropy over supervised answer tokens.
\paragraphhead{Gradient to the write gate}
Consider a single eligible write in one layer. Let $G_t$ be the gradient of the second loss with respect to $S_t$. Holding the incoming state and candidate fixed, the local derivative through the mixing operation in Eq.~\eqref{eq:update} is
\begin{equation}
\frac{\partial \mathcal L_{\mathrm{aux}}}{\partial\gamma_t}
=\sum_h\left\langle G_t^h,\ P(F_t^h)-S_{t-1}^h\right\rangle_F .
\label{eq:gatecredit}
\end{equation}
The heads share a gate. If moving toward the proposed update lowers the loss, the derivative is negative and favors a stronger write. A proposal equal to the incoming state gives zero local gradient.
\paragraphhead{Two gradient paths}
The auxiliary term trains the decoder directly. We also take the gradient on each copied Slow state and propagate it through the original history. Both contributions accumulate with the native gradient before one optimizer step.
\paragraphhead{Inference and storage}
Only the ordinary path runs at inference. With $H$ heads per layer, Slow adds $30H d_kd_v$ elements per stream. The projection rank affects the write computation, while the stored matrix retains its full size. Our evaluation masks attention over the full input. Physical KV eviction, peak memory and latency remain unmeasured.
\clearpage
\twocolumn[{
\begin{minipage}{\textwidth}\csname @namedef\endcsname{@captype}{figure}
\centering
\includegraphics[width=\linewidth]{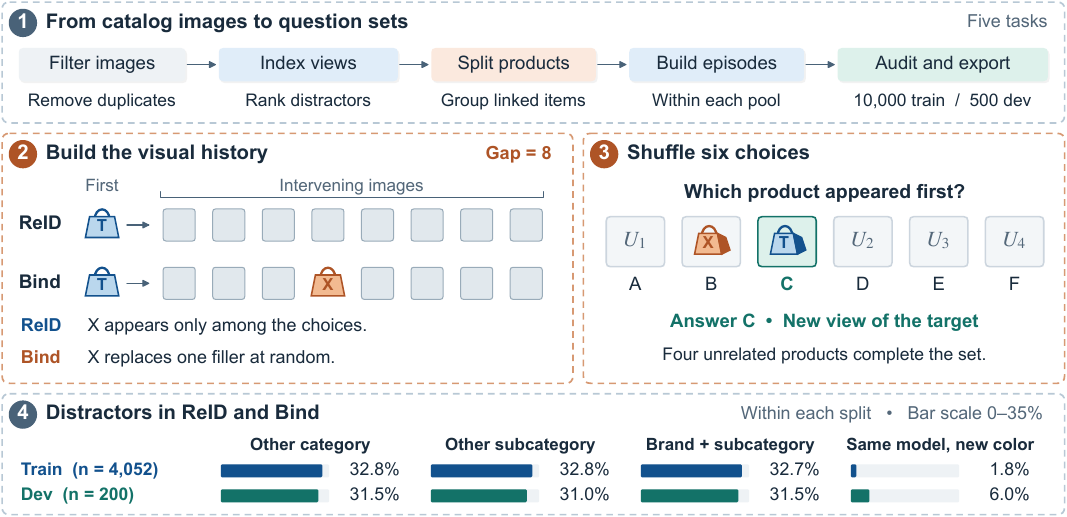}
\caption{\textbf{Recognizing the first item with a familiar distractor.} \panelref{1} ItemMEM splits products before assembling questions. \panelref{2} Each row places eight images after target T. In Bind, X replaces one filler. \panelref{3} Choice C shows T from a new view. B shows X. In Bind both products appear in the stream. \panelref{4} Bar lengths give the share of identity questions in each distractor tier within a split.}
\label{fig:data}
\end{minipage}\par\vspace{7pt}
}]
\section{ItemMEM}
We build six-choice questions from a multi-view product catalog. The pipeline groups linked products before splitting the catalog, filters duplicate views and ranks distractors by metadata and visual similarity. It exports 10,000 training examples and 500 development questions, 100 per task.

\paragraphhead{Recognition with and without a familiar distractor}
In ReID, only one of the six candidate products appears in the history. In Bind, a second candidate also appears at a later position. Both tasks ask for the first product from a new view. Figure~\ref{fig:data} illustrates the two histories with the same choices.

\paragraphhead{Target position audit}
We matched the correct option's product identifier to the ordered history for all 200 identity questions. The target occurs exactly once, in the first image in 100/100 ReID and 100/100 Bind cases. A model could solve both tasks by retaining only the first product. Bind therefore cannot establish that the model compares the order of two arbitrary events.

\paragraphhead{Other tasks}
Dedup tests recognition of repeated products. Count asks for the number of distinct products and the target's first-appearance rank. Absent tests whether the queried product appeared and, if so, which view matches it. These tasks contribute to overall accuracy.

\paragraphhead{Gap and visibility}
The gap counts images after the target and before the question, including X in Bind. We call gaps of 1 and 8 images near, and 32 and 128 far. Separately, we check whether any target visual token remains directly accessible when the question begins.

\section{Evaluation protocol}
We fine-tune all parameters for 314 updates (two epochs, batch size 64, seed 42). We score the answer position under greedy decoding. Chance accuracy is 16.7\%.

\paragraphhead{Attention window}
Each image forms a segment. The final segment contains the question and choices. For token $i$ in a segment starting at $s_k$, attention covers $\max(0,s_k-2048)\leq j\leq i$. The target remains directly visible in 103 of 106 near cases and none of the 94 far cases.

\paragraphhead{Accuracy}
Accuracy is the percentage of correct answers. We compute differences in percentage points (pp) before rounding. Overall pools all 500 questions. Near and far accuracy pool the two identity tasks by question count.

\paragraphhead{Separation and availability}
The recorded history and choice fields share no product IDs between splits. This check excludes separate query images and cannot rule out overlap between visually similar products. ItemMEM uses a nonpublic catalog. We report aggregate results and do not distribute the images, identifiers or individual predictions. Figure~\ref{fig:data} uses schematic examples.
\paragraphhead{Comparison}
Earlier runs vary the number of states and the write policy. The Slow QA comparison keeps the gate design and inference path fixed. We use the same development questions for every row of Table~\ref{tab:results}. Tidal denotes $\lambda=0.9$ unless specified otherwise. All scores use update 314.
\clearpage
\twocolumn[{
\begin{minipage}{\textwidth}\csname @namedef\endcsname{@captype}{table}
\centering\small
\renewcommand{\arraystretch}{1.14}
\setlength{\tabcolsep}{3pt}
\ifTidalHTML
\begin{tabular}{llrrrrrr}
\else
\begin{tabular*}{\linewidth}{@{\extracolsep{\fill}}llrrrrrr@{}}
\fi
\toprule
Model & Second~state~update & Overall & ReID & Bind & Near & Far & \ifTidalHTML \mbox{Far~correct}\else Far correct\fi\\
\midrule
\multicolumn{8}{@{}l}{\textit{A. Historical controls on the same questions}}\\
\ifTidalHTML \mbox{Single~state}\else Single state\fi & None & 78.0 & 63.0 & 76.0 & 96.2 & 39.4 & 37\\
\ifTidalHTML \mbox{Dual~state}\else Dual state\fi & Every~token & 89.4 & 81.0 & 86.0 & 96.2 & 69.1 & 65\\
\ifTidalHTML \mbox{Dual~state}\else Dual state\fi & Image~end,~overwrite & 84.0 & 76.0 & 84.0 & 97.2 & 60.6 & 57\\
\ifTidalHTML \mbox{Dual~state}\else Dual state\fi & \ifTidalHTML \mbox{Image~end,~fixed~mix~(0.1)}\else Image~end,~fixed~mix~($0.1$)\fi & 82.4 & 68.0 & 80.0 & 98.1 & 46.8 & 44\\
\midrule
\multicolumn{8}{@{}l}{\textit{B. Same architecture and inference path, varying Slow QA weight}}\\
\ifTidalHTML \mbox{Tidal~w/o~Slow~QA}\else Tidal w/o Slow QA\fi & Image~end,~learned~gate & 83.8 & 74.0 & 83.0 & 97.2 & 57.4 & 54\\
\ifTidalHTML \mbox{Tidal~$(\lambda=0.1)$}\else Tidal ($\lambda=0.1$)\fi & Image~end,~learned~gate & 91.0 & 87.0 & \textbf{92.0} & \textbf{99.1} & 78.7 & 74\\
\rowwash \ifTidalHTML \mbox{Tidal~$(\lambda=0.9)$}\else Tidal ($\lambda=0.9$)\fi & Image~end,~learned~gate & \textbf{93.0} & \textbf{91.0} & \textbf{92.0} & 97.2 & \textbf{85.1} & \textbf{80}\\
\bottomrule
\ifTidalHTML
\end{tabular}
\else
\end{tabular*}
\fi
\caption{\textbf{ItemMEM development accuracy (\%).} Overall covers 500 questions. Near ($n=106$) and Far ($n=94$) pool ReID and Bind. Far correct gives counts. Bold marks column maxima. Training protocols differ between blocks.}
\label{tab:results}
\end{minipage}\par\vspace{7pt}
\begin{minipage}{\textwidth}\csname @namedef\endcsname{@captype}{figure}
\centering
\includegraphics[width=\linewidth]{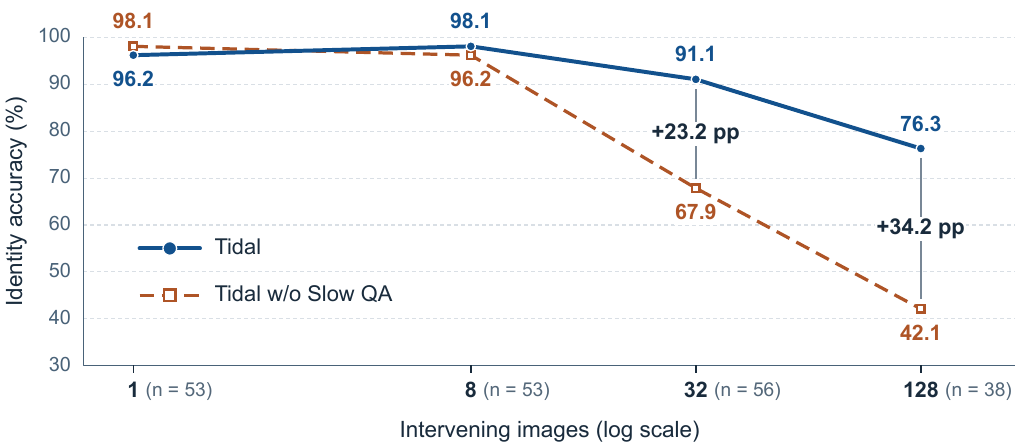}
\caption{\textbf{Tidal gains 13 correct answers at each long gap.} Points show pooled ReID and Bind accuracy for distinct groups of $n$ questions. Vertical lines mark the gain over Tidal w/o Slow QA in percentage points (pp).}
\label{fig:a6retention}
\end{minipage}\par\vspace{7pt}
}]
\section{Capacity, write timing and Slow QA}
\paragraphhead{A second state}
Updating two states at every token outperforms a single state by 11.4 pp (Table~\ref{tab:results}A). This comparison changes storage and computation. At equal state capacity, image-end overwrite trails the token-wise model by 5.4 pp (paired 95\% bootstrap interval $[-8.6,-2.2]$ pp over questions). The token-wise model can also write during the question. Mixing in 10\% of each proposal at image ends yields 82.4\% overall.
\paragraphhead{Holding capacity fixed}
Within block B, adding Slow QA at $\lambda=0.9$ increases the number correct from 419 to 465. Of the 46 net gains, 17 come from ReID, nine from Bind, 16 from Dedup and two each from Count and Absent. Tidal exceeds the historical token-wise model by 3.6 pp overall and 16.0 pp on distant identity. This cross-block difference cannot isolate the effect of the gate.
\newpage
\paragraphhead{Beyond the window}
At 32 images the number correct rises from 38 to 51 out of 56. At 128 it rises from 16 to 29 out of 38. Each gap contributes nine extra ReID and four extra Bind answers. The same gain of 13 yields 23.2 and 34.2 pp because group sizes differ (Figure~\ref{fig:a6retention}). Each gap uses different questions.
\par
Distant ReID improves from 29 to 47 correct out of 53 (54.7\% to 88.7\%). Distant Bind rises from 25 to 33 out of 41 (61.0\% to 80.5\%). Thus, 26 of the 46 net gains overall come from the 94 distant identity questions. The improvement persists when two candidates are familiar.
\paragraphhead{Near the target}
At one image, accuracy falls from 98.1\% to 96.2\%. At eight, it rises from 96.2\% to 98.1\%. Both runs answer 103 of 106 near questions correctly, leaving little room for improvement.
\paragraphhead{Loss weight}
Raising $\lambda$ from 0.1 to 0.9 adds six net correct distant ReID answers. Distant Bind stays at 80.5\%. One seed cannot establish an optimal weight.
\clearpage
\twocolumn[{
\begin{minipage}{\textwidth}\csname @namedef\endcsname{@captype}{figure}
\centering
\includegraphics[width=\linewidth]{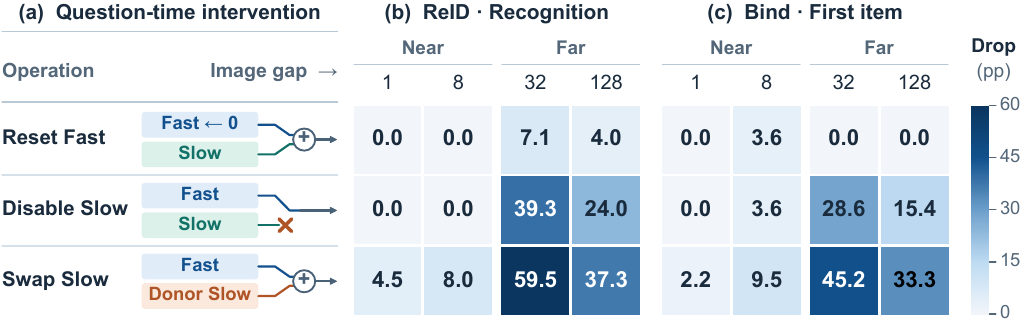}
\caption{\textbf{Both tasks rely more on Slow readout at long gaps.} (a) A cross marks a blocked readout. Swapping Slow substitutes another history's state. (b--c) Columns show the number of intervening images. Each cell gives restored accuracy minus accuracy after intervention in percentage points. Both tasks share one scale.}
\label{fig:interventions}
\end{minipage}\par\vspace{7pt}
\begin{minipage}{\textwidth}\csname @namedef\endcsname{@captype}{table}
\centering\small
\begin{tabular*}{\linewidth}{@{\extracolsep{\fill}}lrrrrrrr@{}}
\toprule
Condition & Overall & ReID & Bind & Near & Far & Far correct & Far change (pp)\\
\midrule
Restored & 93.0 & 91.0 & 92.0 & 97.2 & 85.1 & 80 & ---\\
Reset Fast & 92.8 & 88.0 & 91.0 & 96.2 & 81.9 & 77 & $-3.2$\\
Disable Slow readout & 85.0 & 74.0 & 81.0 & 96.2 & 56.4 & 53 & $-28.7$\\
Swap Slow & 77.7 & 62.0 & 71.7 & 91.2 & 39.4 & 37 & $-45.7$\\
\bottomrule
\end{tabular*}
\caption{\textbf{Question-time interventions.} Accuracy (\%) and net changes from the restored model on the same questions. Far correct counts answers out of 94. Swaps average three donor assignments with the same model weights.}
\label{tab:test}
\end{minipage}\par\vspace{7pt}
}]
\section{Interventions on memory}
We save the recurrent states, convolutional caches and visible KV entries immediately before each question. Restoring these snapshots reproduces all 500 original answers. For each intervention we restore again and change one path, keeping the question, choices and other caches fixed (Table~\ref{tab:test}).
\paragraphhead{Resetting Fast}
We zero the incoming Fast state. For chunks that cross the question boundary we suppress updates over the replayed prefix. Fast can still process the question. The reset costs three distant answers. It leaves intact the contribution Fast already made to Slow while encoding the history.
\paragraphhead{Blocking Slow}
We suppress Slow's additive readout throughout the question, options and decoding. At a gap of 32 images, ReID accuracy falls from 28/28 to 17/28. Bind loses eight correct answers at the same gap. Together these account for 19 of the 27 distant answers lost on net (Figure~\ref{fig:interventions}).
\paragraphhead{Changing history}

We use three one-to-one donor assignments. Matching favors similar history lengths and filters out related products and near-duplicate images. Each recipient gets a different donor in each assignment.
Substituting another stream's Slow state preserves its shape but changes the information it carries. Distant accuracy drops to 39.4\%, below the 56.4\% obtained with Slow blocked. An inconsistent history may actively interfere with the answer.
\subsection{Training gains and readout losses}
\begin{table}[H]\centering\small
\begin{tabular*}{\linewidth}{@{\extracolsep{\fill}}lrrrr@{}}
\toprule
Gap & $n$ & No Slow QA & Tidal & Slow blocked\\
\midrule
32 & 56 & 38 & 51 & 32\\
128 & 38 & 16 & 29 & 21\\
\midrule
Total & 94 & 54 & 80 & 53\\
\bottomrule
\end{tabular*}
\caption{\textbf{Distant correct answers.} The first comparison changes training. The second blocks readout in Tidal.}
\end{table}
Training adds 13 net correct answers at each long gap. Blocking Slow costs 19 at 32 images and eight at 128. Pooling both gaps hides this difference.
\par
At 32 images, Tidal answers all 28 ReID questions correctly. Blocking Slow costs 11 answers, while the control trained without Slow QA misses only nine. At least two losses therefore occur on questions both models originally answer correctly. Aggregate scores cannot identify the exact overlap.
\paragraphhead{Distance and visibility}
Blocking Slow costs only one net answer nearby. Yet 103 of 106 nearby targets remain visible to attention. This confounds distance with direct access to the target. Resetting Fast also costs one net answer nearby, so the evidence does not establish a clean division of labor by distance.
\clearpage
\section{What the comparisons establish}
\paragraphhead{Training cost and credit assignment}
Slow QA adds a forward and backward pass over the question and choices. Matching optimizer steps leaves training compute unequal. An extra ordinary answer pass with a comparable budget would test the effect of repeated supervision. Stopping the gradient at the copied Slow states would preserve direct decoder supervision while removing the auxiliary gradient through history. Neither comparison is available here.
\par
The runs share an evaluation protocol. We could not independently verify identical example order, full optimizer settings or evaluator implementations. The training gains therefore describe the complete configurations.
\paragraphhead{Write strength}
At the final training update, differences between layer means account for 97.2\% of the variance in Tidal's gate coefficients. This snapshot cannot establish that larger writes favor useful images. Re-encoding each history with a fixed coefficient per layer would test whether adapting the gate to individual images matters.
\section{Related work}
\paragraphhead{Recurrent supervision}
Lee et al.~\cite{lee2026balancing} combine standard supervision with a second prediction loss that blocks attention across segments while recurrent states persist. Slow QA additionally excludes the native recurrent state at the question boundary. A direct test would retain both Fast and Slow in the second pass while withholding historical KV entries and convolutional caches. Our ordinary QA control omits the entire second pass, so it cannot establish the benefit of excluding Fast specifically.
\paragraphhead{Preserving context}
ICAE compresses text into memory slots \cite{ge2023icae}. MC-ViT consolidates visual activations across segments \cite{balazevic2024mc}. MaLoW trains a recurrent writer to encode earlier blocks in LoRA weights for a frozen decoder \cite{liu2026malow}. Tidal stores history in a separate state per recurrent layer.
\paragraphhead{Update schedules}
Multiscale recurrent networks can learn when to change state \cite{chung2016multiscale}. StreamTTT updates fast weights over token chunks \cite{chen2026streamttt}. InfiniteVL-Online combines Gated DeltaNet, local attention and attention sinks \cite{tao2025infinitevl}. Tidal fixes write opportunities at image ends and learns how much of Fast to transfer.
\paragraphhead{Visual recall}
Visual Haystacks tests multi-image retrieval \cite{wu2024haystacks}. OVO-Bench and StreamArena study online video understanding \cite{niu2025ovo,zhang2026streamarena}. ItemMEM varies the gap after the first product and measures its visibility when the question arrives.
\newpage
\section{Conclusion}
Slow QA lets a question that arrives late in a stream supervise what the model wrote earlier. With the same inference architecture, it yields 26 more correct answers on 94 distant identity questions. Replacing the slow state with one from a different stream further shows that the decoder is sensitive to which history it reads. A next test is to ask about several moments in the same video, where remembering the first observation alone cannot suffice.
\begingroup\small
\makeatletter
\let\oldbib\thebibliography
\renewcommand{\thebibliography}[1]{\oldbib{#1}\setlength{\itemsep}{3pt}\setlength{\parsep}{0pt}}
\makeatother

\endgroup

\begin{thebibliography}{10}

\bibitem{balazevic2024mc}
I.~Balazevic, Y.~Shi, P.~Papalampidi, R.~Chaabouni, S.~Koppula, and O.~J. Henaff.
\newblock Memory consolidation enables long-context video understanding.
\newblock In {\em Proceedings of the 41st International Conference on Machine Learning}, volume 235, pages 2527--2542, 2024.

\bibitem{chen2026streamttt}
J.~Chen, Z.~Zhong, and M.~Z. Shou.
\newblock {StreamTTT}: Reconciling real-time perception and long-term memory in streaming {VLMs}.
\newblock \href{https://arxiv.org/abs/2608.13416v4}{arXiv:2608.13416v4}, 2026.

\bibitem{chung2016multiscale}
J.~Chung, S.~Ahn, and Y.~Bengio.
\newblock Hierarchical multiscale recurrent neural networks.
\newblock \href{https://arxiv.org/abs/1609.01704}{arXiv:1609.01704}, 2016.

\bibitem{ge2023icae}
T.~Ge, J.~Hu, L.~Wang, X.~Wang, S.-Q. Chen, and F.~Wei.
\newblock In-context autoencoder for context compression in a large language model.
\newblock \href{https://arxiv.org/abs/2307.06945}{arXiv:2307.06945}, 2023.

\bibitem{lee2026balancing}
H.~Lee, J.~Singh, Z.~Khan, J.~C.-Y. Chen, E.~Stengel-Eskin, A.~Sordoni, A.~Cohan, and M.~Bansal.
\newblock Balancing memory pathways: Analyzing and improving memory utilization in hybrid {LMs}.
\newblock \href{https://arxiv.org/abs/2610.06750v1}{arXiv:2610.06750v1}, 2026.

\bibitem{liu2026malow}
Z.~Liu, J.~Lin, L.~Zhang, Y.~Zhong, and Y.~Li.
\newblock Memory as weights: Internalizing long-term history for streaming videos.
\newblock \href{https://arxiv.org/abs/2610.22070v1}{arXiv:2610.22070v1}, 2026.

\bibitem{niu2025ovo}
J.~Niu, Y.~Li, Z.~Miao, C.~Ge, Y.~Zhou, Q.~He, X.~Dong, H.~Duan, S.~Ding, R.~Qian, P.~Zhang, Y.~Zang, Y.~Cao, C.~He, and J.~Wang.
\newblock {OVO-Bench}: How far is your video-{LLMs} from real-world online video understanding?
\newblock In {\em Proceedings of the IEEE/CVF Conference on Computer Vision and Pattern Recognition}, pages 18902--18913, 2025.

\bibitem{tao2025infinitevl}
H.~Tao, B.~Liao, S.~Chen, H.~Yin, Q.~Zhang, W.~Liu, and X.~Wang.
\newblock {InfiniteVL}: Synergizing linear and sparse attention for highly-efficient, unlimited-input vision-language models.
\newblock \href{https://arxiv.org/abs/2512.08829v2}{arXiv:2512.08829v2}, 2025.

\bibitem{wu2024haystacks}
T.-H. Wu, G.~Biamby, J.~Quenum, R.~Gupta, J.~E. Gonzalez, T.~Darrell, and D.~M. Chan.
\newblock Visual haystacks: A vision-centric needle-in-a-haystack benchmark.
\newblock \href{https://arxiv.org/abs/2407.13766}{arXiv:2407.13766}, 2024.

\bibitem{yang2024gated}
S.~Yang, J.~Kautz, and A.~Hatamizadeh.
\newblock Gated delta networks: Improving {Mamba2} with delta rule.
\newblock arXiv:2412.06464, 2024.

\bibitem{zhang2026streamarena}
X.~Zhang, G.~Li, Y.~Zhu, S.~Wang, S.~Wu, S.~Yu, M.~Chu, Y.~Lu, and J.~Jia.
\newblock {StreamArena}: Toward continuous, interactive, and long-horizon agentic streaming video understanding.
\newblock \href{https://arxiv.org/abs/2608.05703}{arXiv:2608.05703}, 2026.

\end{thebibliography}
\end{document}